\documentclass[letterpaper, 10pt, conference]{ieeeconf}
\IEEEoverridecommandlockouts    

\usepackage{multirow}
\usepackage{lipsum}
\usepackage{amsmath}
\usepackage{amssymb}
\usepackage{graphicx}
\graphicspath{{./Figures/}}

\usepackage{svg}

\usepackage{amsmath,amsfonts}
\usepackage{array}
\usepackage{textcomp}
\usepackage{stfloats}
\usepackage{url}
\usepackage{verbatim}
\usepackage{graphicx}
\usepackage{xurl}
\usepackage{tabularx}
\usepackage{multirow}

\usepackage[caption=false,font=normalsize,labelfont=sf,textfont=sf]{subfig}

\usepackage{cite}
\usepackage{xcolor}
\usepackage{float}
\usepackage{makecell}
\usepackage{placeins}
\usepackage{booktabs}
\usepackage{caption}
\usepackage{ragged2e}
\newcolumntype{J}[1]{>{\justifying\arraybackslash}p{#1}}

\usepackage[ruled,vlined,linesnumbered]{algorithm2e}

\SetKwInput{KwInput}{Input}
\SetKwInput{KwOutput}{Output}

\DontPrintSemicolon   
\SetAlFnt{\footnotesize} 

\title{\LARGE \bf A Hyper-Metaheuristic for Vehicle Routing Problem with Drones}

\author{
	\parbox{\textwidth}{%
		\centering
		Shuo He$^*$, Jose Escribano, Panagiotis Angeloudis
	}%
	\thanks{All authors are with the Transport Section, Department of Civil and Environmental Engineering, Imperial College London, London SW7 2AZ, United Kingdom. $^*$Corresponding author: S. He (email: s.he24@imperial.ac.uk) \newline\hspace*{0.35em}
    \textbf{\textit{Accepted for publication in the proceedings of The 29th IEEE International Conference on Intelligent Transportation Systems (IEEE ITSC 2026).}}}
}

\begin{document}


	
\maketitle
\thispagestyle{empty}
\pagestyle{empty}

\begin{abstract}
Vehicle Routing Problems with Drones (VRP-D) optimize routing plans for both trucks and drones in a synchronized manner, creating a strongly coupled decision space that is difficult to perform more efficient searches at practical scales within strict time budgets for heuristic and metaheuristic algorithms.
This paper proposes a hyper-metaheuristic that augments Adaptive Large Neighborhood Search (ALNS) with deep reinforcement learning (DRL) to adaptively control the search process during optimization. 
The selection procedure for ALNS hyper-parameters is modeled as a reinforcement learning process.
Specifically, the state space covers the information of search progress, solution quality and truck-drone awareness features, the agent composed of Double Branching Dueling Deep Q-Network (DQN) with learnable branch weights is responsible for selecting a multi-discrete action, and the stage-aware exponential reward function shapes cost reduction feedback for better convergence.
The computational analysis indicates that RL-enhanced ALNS outperforms vanilla ALNS and other baseline algorithms, with the incorporation of truck-drone awareness information producing the largest cost reduction across different instance scales under a strict time budget.
Additionally, a case study and sensitivity analysis based on the London road network further demonstrates algorithmic improvements and sensitivity trends with respect to drone speed and endurance.

\end{abstract}
\section{Introduction}
\label{sec:introduction}

Unmanned aerial vehicles (UAVs), commonly known as drones, have driven advances in urban logistics over the past decade.
A drone is an aircraft without an onboard human pilot and can be monitored and controlled remotely over long distances.
Compared with traditional delivery trucks, drones offer attractive advantages
such as operating outside the fixed road network, 
moving with a higher speed in urban areas, 
having cheaper operational cost per kilometer travelled \cite{haidari2016economic}, 
and being potential to mitigate air pollution than conventional vehicles \cite{goodchild2018delivery}.
In industry, several pioneering companies, including Amazon, DHL, UPS, Alibaba, Meituan, and SF Express, have conducted field trials and, in some cases, progressed toward large-scale operational deployment.
For instance, Amazon started to plan commercial drone delivery by unveiling Prime Air in late 2013, which helped accelerate industry-wide exploration of drone-enabled last-mile services \cite{cbs2013}.
Also, DHL successfully integrated its unmanned DHL "PARCELCOPTER" into its logistics chain in 2016 \cite{DHL2016}, representing the first time worldwide that a logistics company incorporated drones into an entire supply chain.

\begin{figure}[htbp]
    \centering
    \includegraphics[width=0.40\textwidth, trim=0 7 0 11, clip]{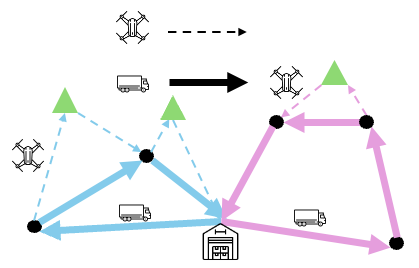}
    \vspace{-0.60em}
    \caption{A diagram of VRP-D solution consisting of two truck-drone tandems, where circles represent truck customers and triangle represent drone customers.}
    \label{fig:diagram}
\end{figure}

In recent years, both academia and industry have engaged in the cooperative mode of trucks and drones in the dispatching problem in last-mile urban delivery, particularly in parcel delivery phase, they pay significant attention to VRP-D. VRP-D is a new type of Vehicle Routing Problem (VRP), where trucks work together with one or more drones to serve customers. Different from conventional VRP where truck fleet solely completes the delivery task, VRP-D operates in a way that trucks act as mobile launch and recovery bases, and each customer is served once by either a truck or a drone, while respecting truck–drone synchronization, typically minimizing total makespan or cost.

Despite recent progress, solving VRP-D at practical scales remains challenging because the strong coupling between truck routes and drone sorties under endurance, payload, and synchronization constraints substantially enlarges the joint decision space and increases computational effort, creating a sharp trade-off between instance size and solution time and making it difficult to obtain high-quality solutions within operational time budgets.
Heuristics and metaheuristics algorithms offer competitive performance compared with exact algorithms in various instance scales, nonetheless, their success frequently relies on carefully crafted rules and specialized tuning expertise, which can be instance-dependent and fragile within strict time budget.
Motivated by this limitation, we propose a RL-enhanced ALNS framework that learns to adaptively control the search process from feedback gathered during optimization. By combining ALNS’s strong feasibility-preserving neighborhood design with RL control, the proposed approach improves solution quality and robustness within fixed time limits across diverse VRP-D instances.
In summary, the contributions of our work can be summarized as follows:

\begin{itemize}
  \item We present an RL-enhanced ALNS framework for the VRP-D where important search choices are adaptively controlled by an RL agent throughout the optimization process.

  \item We design a compact state representation that captures search progress, solution quality, and truck-drone awareness information, together with an action space aligned with ALNS control decisions, as well as a reward mechanism that reflects incremental improvement by exponential functions, thereby stabilizing learning under noisy optimization feedback.

  \item We demonstrate the substantial advantages of our proposed algorithms over various baseline algorithms by showing that our best-performing algorithm achieves $30.64\%$ cost reduction in average over the initial truck-only baseline, and we clarify the influence of several drone features on the solutions.
\end{itemize}

\section{Literature Review}
\label{sec:Literature Review}

\subsection{Vehicle Routing Problem with Drones}
\label{subsec: Vehicle Routing Problem with Drones}

In this section, we review recent methods for solving VRP-D variants, both from the aspect of modeling enrichments and solution approaches.

Wang et al. \cite{wang2017vehicle} first introduce a synchronized multi-truck–drone variant of Vehicle Routing Problem (VRP), where each truck is equipped with a  drone that can be launched and retrieved at the depot or any customer site.
Expanding upon this synchronized framework, Bakir et al. \cite{bakir2020optimizing} extend the synchronized VRP-D by enabling reassignment of drones among trucks and allowing for customer revisitation by solving a partially time–space-expanded Mixed Integer Linear Programming (MILP) via a dynamic discretization discovery algorithm.
A VRP-D variant with multiple drones per truck is addressed by Takme et al. \cite{tamke2021branch} using branch-and-cut (BnC), and related works \cite{zhen2023branch, li2023branch} apply branch-price-and-cut (BPnC) under various VRP-D formulations.
By incorporating docking hubs that facilitate drone launch and retrieval independent of truck synchronization, Xia et al. \cite{xia2023branch} extend the model of \cite{wang2017vehicle} and address the established MILP formulation by modified BPnC.

In addition to exact algorithms, researchers have developed multiple heuristic and metaheuristic (hereinafter collectively referred to as “heuristic”) approaches to solve the VRP-D.
Schermer et al. \cite{schermer2018algorithms} propose two heuristics for the VRP-D formulated in \cite{wang2017vehicle} aimed at minimizing makespan, employing a route-first, cluster-second truck-only initialization followed by local search refinement.
Similarly, \cite{liu2020two, gu2022hierarchical} incorporate local search components adapted to their specific modeling assumptions.
As a key methodology reference to our study, Sacramento et al. \cite{sacramento2019adaptive} expand the Flying Sidekick Traveling Salesman Problem (TSP) proposed in \cite{murray2015flying} to a capacitated multi-truck multi-drone setting with time constraints and address the problem by ALNS.
To integrate customer service time windows, Kuo et al. \cite{kuo2022vehicle} extend the problem formulation presented in \cite{wang2017vehicle} and solve it via Variable Neighborhood Search.
Focusing on environmental impacts, Chiang et al. \cite{chiang2019impact} incorporate $CO_2$ energy factors into a variant of VRP-D and apply a Genetic Algorithm to reduce overall energy consumption.

In summary, existing VRP-D research generally follows two paradigms: exact algorithms, which offer high modelling fidelity but often face scalability challenges in industrial applications, and heuristic approaches, which generate competitive solutions within reasonable computational time yet depend heavily on expert knowledge and manual design.
This trade-off is not exclusive to VRP-D, and it is commonly observed in constrained combinatorial optimization (CO). To address the dilemma, this paper proposes the utilization of RL to inform heuristic decisions. Due to the scarcity of RL-enhanced research particularly addressing VRP-D, we will thereafter refer the more extensive literature on RL-enhanced CO to provide a comprehensive methodological context.

\subsection{RL enhanced heuristics for Combinatorial Optimization}

RL has been increasingly combined with heuristics as a decision-support layer to tackle challenging combinatorial optimization problems in algorithm selection, initialization, parameter control, cooperation, etc. for improving solution quality and robustness.

Specifically, for ALNS, Johnn et al. \cite{johnn2024graph} propose a Graph Neural Network (GNN)-based DRL layer for operator selection, outperforming roulette-wheel selection but suffering from high training cost and reduced inference efficiency due to GNN overhead.
Reijnen et al. \cite{reijnen2024online} develop an online DRL controller integrated with the ALNS structure which outperforms vanilla/Bayesian-tuned ALNS baselines for classical Capacitated VRP and TSP. However, it incurs substantial runtime overhead during inference and does not exploit information from specific solution structures.

Beyond ALNS, Falkner et al. \cite{falkner2022learning} employ GNN to enhance Local Search and Large Neighborhood Search for CO problems, achieving superior outcomes compared to manually designed controllers.
Moreover, stochastic mining complex optimization \cite{yaakoubi2023learning} and various routing optimization \cite{zou2024reinforcement} both adopt RL to improve the decision making, and these studies provide insights into industrial scale challenges.
In the context of VRP-D, Imran et al. \cite{imran2024smartpathfinder} integrates an RL controller into a memetic heuristic algorithm to balance solution quality and makespan, while the learned policy is tightly coupled to the underlying heuristic logic and thus less transferable.
For solution-construction approaches, Hottung et al. \cite{hottung2019neural} incorporate an attention-based reinforce neural generator to generate neighborhood repair operators of LNS for Capacitated and Split-Delivery VRP, enhancing performance compared to exclusively handcrafted LNS for instances involving several hundred customers, whereas their proposed learning mechanism covers only part of the construction phases.

Overall, research on RL-enhanced heuristics for VRP-D is limited and does not highlight the crucial truck-drone features of VRP-D.
Meanwhile, in broader CO scenarios, current RL approaches frequently encounter issues such as elevated inference costs, the necessity for longer budgets to attain stable returns, and poor transferability and robustness.
This study presents a lightweight RL-enhanced ALNS for VRP-D, where the observed status captures not only the changes of search progress and solution quality but also truck-drone awareness information, achieving superior outcomes compared to baseline models across various scales within a strict time budget.

\section{Problem Definition}
\label{sec:Problem Definition}

\subsection{Vehicle Routing Problem with Drones}

We define and formulate the VRP-D model as an extension of the mathematical model developed in \cite{sacramento2019adaptive}.
In the problem setting, VRP-D seeks coordinated truck routes and drone \textit{sorties} (\textit{i.e.}, individual drone trips launched from and retrieved by the truck) over graph $G=(V,A)$, where $V = \{0\} \cup C$ is the node set comprising the depot $0$ and the customer set $C = \{c_1, c_2, \ldots, c_n\}$, and $A$ is the set of the arcs. Truck set and drone set are separately denoted by $T$ and $D$, and each truck $t \in T$ is equipped with a dedicated drone $d \in D$. We adopt the following notations to formulate the objective for minimizing the total operational cost.
For each arc $(i,j)\in A$, the transportation cost and the constant cost (\textit{e.g.}, labor expenses, etc.) for the truck are respectively denoted by $c_{ij}^{T}$ and $c_{ij}^{T_c}$, while the transportation cost for the drone is denoted by $c_{ij}^{D}$. Each cost is proportional to distance and calculated based on a distance unit rate.
Let $x_{ij}^{t}\in\{0,1\}$ be a binary variable equal to $1$ if truck $t\in T$ traverses arc $(i,j)\in A$, and $0$ otherwise. 
Likewise, $y_{ikj}^{d}\in\{0,1\}$ equals $1$ if drone $d\in D$ flies along arcs $(i,k) \in A$ and $(k,j) \in A$, corresponding to a \textit{sortie} $(i,k,j)$, and $0$ otherwise.
The objective function is defined as Equation \ref{eq:total_cost} to minimize the cost associated with both the truck side and the drone side: 

\begin{equation}
    \begin{aligned}
        \mathop{\mathit{min}}\;\Bigl[
        &\sum_{t\in T}\sum_{(i,j)\in A} (c_{ij}^{T} + c_{ij}^{T_c})\,x_{ij}^{t}
        \;+\; \\
        &\sum_{d\in D}\sum_{(i,k)\in A}\sum_{(k,j)\in A}
        \bigl(c_{ik}^{D}+c_{kj}^{D}\bigr)\,y_{ikj}^{d}
        \Bigr]
    \end{aligned}
    \label{eq:total_cost}
\end{equation}

Additionally, numerous constraints, primarily introduced from \cite{murray2015flying, wang2017vehicle}, exist to ensure operational feasibility and efficiency in the deployment of trucks and drones, incorporating fundamental rules mandates uniformity among trucks (respectively, drones) alongside exclusive customer service.
Truck operations are regulated by conventional VRP feasibility, ensuring a valid depot-to-depot route structure with flow conservation, sub-tour elimination, as well as capacity and route-duration limits.
Drone operations are restricted by \textit{sortie} feasibility, necessitating permissible launch–retrieve pairs and non-overlapping \textit{sortie}s along the truck sequence, as well as payload and endurance limits and synchronization at rendezvous nodes.


\subsection{Adaptive Large Neighborhood Search}
\label{subsection:alns}

ALNS is derived from LNS, which was introduced by Shaw \cite{shaw1998using} and is founded on the principle of incrementally enhancing an initial solution through the iterative processes of destruction and repair.
The ALNS framework subsequently proposed by Ropke et al. \cite{ropke2006adaptive} is an extension of LNS, featuring numerous destroy and repair operators that are statistically selected based on the variation of relevant parameters throughout the search process.

The ALNS algorithm is shown in Algorithm \ref{alg:alns}.
In ALNS, a new solution is generated by applying a destroy operator followed by a repair operator. 
A key parameter is the degree of destruction, which trades off diversification and reconstruction difficulty that a small degree may hinder escaping local minima, whereas an overly large degree may impair the ability to rebuild high-quality solutions. 
For the VRP-D, let $\Omega^{-}$ and $\Omega^{+}$ denote the sets of adapted destroy and repair operators for ALNS, respectively.

At each iteration, destroy and repair operators are separately selected via \textit{roulette wheel selection} according to adaptive weights, which are initialized uniformly and updated based on the operators’ scores and a reaction factor as $w_i' = \rho w_i + (1-\rho) \Psi$, where $w_i'$ and $w_i$ represent the weights before and after update of operator $i$ and $\rho$ represents the reaction factor equaling 0.2.
Also, over a given time window, the cumulative weight gain of the operator is therefore driven by the frequency with which it attains each outcome class $\sigma_1 - \sigma_4$ coded as integer values 0–3, since each occurrence injects the corresponding score $\Psi$ into the update.
To control the search trajectory, ALNS employs a simulated-annealing acceptance rule with temperature $T$ that decreases over searching time: an improving solution is always accepted, while a worsening solution $s^{t}$ is accepted with probability $e^\frac{f(s)-f(s^{t})}{T}$, where $f(s)$ denotes the objective value of $s$.

For the specific destroy and repair operators, in this research, we introduce 4 destroy operators and 6 repair operators as an extension of the portfolios of \cite{sacramento2019adaptive} shown in TABLE \ref{tab:operator}.

\begin{algorithm}[htbp]
\caption{Adaptive Large Neighborhood Search}
\label{alg:alns}

\KwInput{\parbox[t]{0.75\linewidth}{
$T_{init}$\hspace{2em}\texttt{// Initial temperature}\\
$t_{max}$\hspace{2em}\texttt{// Execution time limit}\\
$s_{init}$\hspace{2em}\texttt{// Initial solution}
}}\par\vspace{0.2em}

\KwOutput{\parbox[t]{0.75\linewidth}{
$s^*$\hspace{2em}\texttt{// Best found solution}
}}\par

$s_{curr} = s_{init}$\hspace{2em}\texttt{// Set current solution}\;
$s^* = s_{init}$\hspace{2em}\texttt{// Set best solution}\;
$tp_{start} = \mathrm{CurrentTime}()$\hspace{2em}\texttt{// Get start time}\;
$T_{curr} = T_{init}$\hspace{2em}\texttt{// Set current temperature}\;

\While{$\mathrm{CurrentTime}() - tp_{start} < t_{max}$}{
    $d() = \mathrm{DestroyOperatorSelector}(\Omega^-)$\;
    $r() = \mathrm{RepairOperatorSelector}(\Omega^+)$\;
    $s_{new} = r\!\left(d(s_{curr})\right)$\;

    \If{$\mathrm{Cost}(s_{new}) < \mathrm{Cost}(s^*)$}{
        $s^* = s_{new}$\;
        $s_{curr} = s_{new}$\;
        $\mathrm{UpdateScores}(d(),r(),\sigma_1)$\;
    }

    \ElseIf{$\mathrm{Cost}(s_{new}) < \mathrm{Cost}(s_{curr})$}{
        $s_{curr} = s_{new}$\;
        $\mathrm{UpdateScores}(d(),r(),\sigma_2)$\;
    }

    \ElseIf{$\mathrm{Random(0,1)} < e^{\frac{\mathrm{Cost}(s_{curr})-\mathrm{Cost}(s_{new})}{T_{curr}}}$}{
        $s_{curr} = s_{new}$\;
        $\mathrm{UpdateScores}(d(),r(),\sigma_3)$\;
    }

    \Else{
        $\mathrm{UpdateScores}(d(),r(),\sigma_4)$\;
    }

    $T_{curr} = \min\{T_{curr}*(1-\frac{\mathrm{CurrentTime}() - tp_{start}}{t_{max}}), T_{min}\}$\;

    \If{$\mathrm{UqdateScoresWeightNeeded}(\mathrm{CurrentTime}(),tp_{start},t_{max})$}{
        $\mathrm{UqdateScoresWeight}(\sigma, \rho)$\;
    }
}
\end{algorithm}



\begin{table}[htbp]
    \centering
    \caption{Operator Category}
    \vspace{-0.75em}
    \label{tab:operator}
    \begin{tabular}{>{\raggedright\arraybackslash}p{0.28\linewidth}|p{0.58\linewidth}}
        \hline
        \textbf{Operator Category} & \textbf{Operator Name} \\
        \hline
        
        I. Destroy Operators &
        \begin{tabular}[t]{@{}l@{}}
            1. Random Destroy \\
            2. Cluster Destroy \\
            3. Route Destroy \\
            4. Worst Destroy
        \end{tabular}
        \\
        \hline
        
        II. Repair Operators &
        \begin{tabular}[t]{@{}l@{}}
            1. Greedy truck-first \textit{sortie}-second repair \\
            2. Near-Region truck-first \textit{sortie}-second repair \\
            3. Closest-route insertion repair \\
            4. Weight-aware insertion repair \\
            5. Greedy \textit{sortie}-first truck-second repair \\
            6. Distance-based priority repair
        \end{tabular}
        \\
        \hline
    \end{tabular}
\end{table}

\section{Reinforcement Learning Framework}

\subsection{Markov Decision Process and Reinforcement Learning}


\begin{figure*}[htbp]
    \centering
    \includegraphics[width=0.98\textwidth, trim=0 6 0 9, clip]{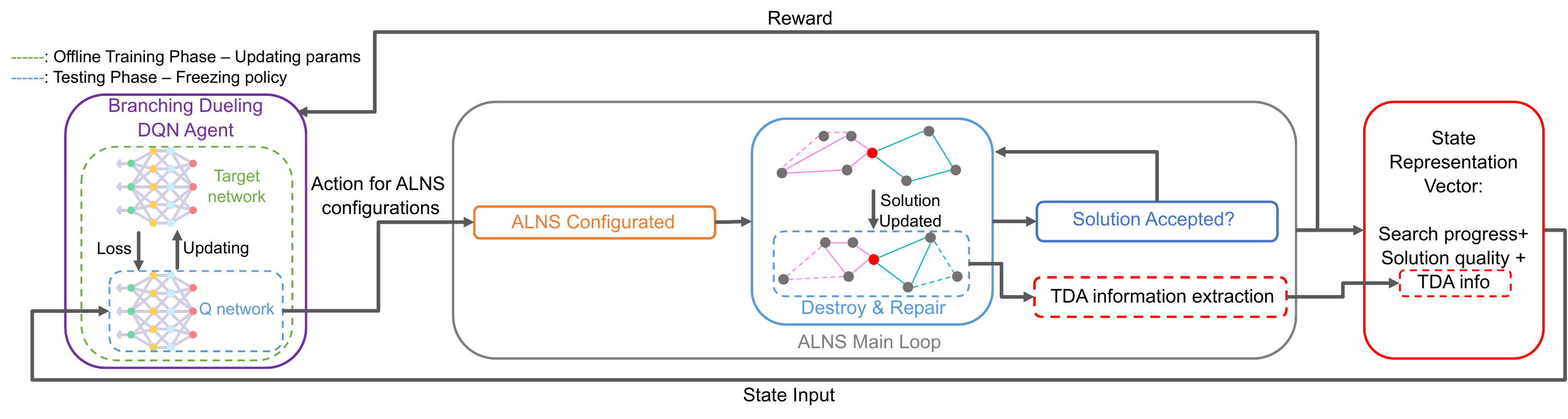}
    \vspace{-0.75em}
    \caption{The framework of the proposed model composed of the interations of DQN Agent and ALNS Loop.}
    \label{fig:framework}
\end{figure*}

As shown in Fig. \ref{fig:framework}, we model the ALNS hyper-parameter selection process as a Markov Decision Process (MDP), which is a mathematical model for sequential decision making when outcomes are uncertain \cite{puterman2014markov}, and the next decision can only be inferred from the current outcome.
This MDP formulation offers the framework upon which the RL agent develops an adaptive hyper-parameter policy.
The traditional ALNS is limited by hyper-parameters established by experts and operator-weight modifications that are primarily dictated by historical performance, potentially responding sluggishly to evolving search conditions.
By contrast, in this setting, we regard the ALNS main loop as the environment, and the deep learning network as the RL agent that interacts with the environment sequentially. Also, the RL agent enables context-aware decisions at each iteration of ALNS, enhances solution quality within time constraints, and assists in the modifications and improvements of higher-level meta-heuristics.
The setting of the RL in this case is defined as follows, and it is represented as a 4-tuple:
\begin{equation}
    \begin{aligned}
        \mathcal{M}=\langle \mathcal{S},\,\mathcal{A},\,P,\,R \rangle
    \end{aligned}
    \label{eq:markov decision formulation}
\end{equation}
where $S$ represents the state space, $\mathcal{A}$ represents the action space, $P$ represents the state transition function, and $R$ represents the reward function.

\subsection{Deep Q-Network Agent}

We utilize the double branching dueling deep Q-network as the agent,
and model the ALNS control decision as a multi-discrete action $a=(a^{(1)},\ldots,a^{(K)})$ with $K=4$ branches corresponding to \textit{destroy operator}, \textit{repair operator}, \textit{removal rate}, and \textit{temperature}.
Given the current state $s_t$, the branching dueling network outputs branch-wise action-value vectors $\{Q^{(k)}_\theta(s_t, a_t^{(k)})\}_{k=1}^{K}$, where $Q^{(k)}_\theta$ denotes the branch contribution extracted at the chosen action, and a scalar state-value $V_\theta(s_t)$. For each branch $k$, we use the dueling aggregation in a learnable weighted average way to calculate Q-value for selecting actions:
\begin{equation}
    Q_\theta(s_t,a_t) \;=\; V_\theta(s)\;+\;\sum_{k=1}^{K} w_\theta^{(k)} \, Q^{(k)}_\theta(s_t, a_t^{(k)})
    \label{eq:q_value}
\end{equation}
The branch weights are parameterized by learnable head logits contained in $\theta$:
\begin{equation}
    w_{\theta}^{(k)}=\frac{\exp\!\left(hl_{\theta}^{(k)}\right)}{\sum_{j=1}^{K}\exp\!\left(hl_{\theta}^{(j)}\right)}, \quad k=1,\ldots,K
    \label{eq:w_theta}
\end{equation}
where ${hl}\in\mathbb{R}^{K}$ are trainable logits, and the $w_{\theta}$ satisfies $\sum_{k=1}^{K} w_{\theta}^{(k)} = 1$ and $ w_{\theta}^{(k)} \ge 0$.

In the training phase, to mitigate overestimation, we adopt a Double-DQN target: the online network selects the greedy action in each for the next state:
\begin{equation}
    a^{(k)\,*}_{t+1} \;=\; \arg\max_{b\in\mathcal{A}^{(k)}} Q^{(k)}_\theta(s_{t+1},b),
    \quad k=1,\ldots,K
\label{eq:double_select}
\end{equation}
and the target network $\theta^{-}$ evaluates these actions to form the next-state estimate
\begin{equation}
    Q_{\theta^-}(s_{t+1},a^*_{t+1})
    \;=\;
    V_{\theta^-}(s_{t+1})
    \;+\;
    \sum_{k=1}^{K} w_{\theta}^{(k)} \, Q^{(k)}_{\theta^-}\!\bigl(s_{t+1},a^{(k)\,*}_{t+1}\bigr)
\label{eq:double_eval}
\end{equation}
yielding the Time-Difference (TD) target
\begin{equation}
    y_t \;=\; r_t \;+\; \gamma(1-d_t)\, Q_{\theta^-}(s_{t+1},a^*_{t+1})
\label{eq:td_target}
\end{equation}
where $d_t\in\{0,1\}$ indicates termination.
The online parameters are updated by minimizing the squared TD error with an entropy regularizer that prevents premature collapse of branch weights:
\begin{equation}
    \begin{aligned}
        \mathcal{L}(\theta)
        \;&=\;
        \mathbb{E}\Bigl[\bigl(Q_\theta(s_t,a_t)-y_t\bigr)^2\Bigr]
        \;-\;
        \lambda\,\mathcal{H}(w_{\theta}) \\
        \mathcal{H}(w_{\theta})&=-\sum_{k=1}^{K} w_{\theta}^{(k)}\log(w_{\theta}^{(k)}+\varepsilon)
    \end{aligned}
    \label{eq:loss_entropy}
\end{equation}
with $\lambda>0$ and a small $\varepsilon = e^{-8}$ for numerical stability.
We perform gradient-based optimization with gradient clipping to minimize $\mathcal{L}(\theta)$, and periodically update the target network via
$\theta^- \leftarrow \theta$.

\subsection{State Space}

The state $\mathcal{S}$ conveys information regarding the current search iteration of ALNS to the agent, enabling the agent to formulate an approximate decision for the subsequent action through the network. We categorize $\mathcal{S}$ into three groups as outlined in TABLE \ref{tab:state_variables}, encompassing variables related to search progress, solution quality \cite{reijnen2024online}, and truck-drone awareness information. Specifically, SR and CR symbolize the float features representing the time ratio of the search time budget without the enhancement of the best solution and the consumption ratio of the time budget; NA, BI, NC, and NB signify the comparative variables between the new solution and the current/best solutions; RCU, RCO, and RN indicate the variables that extract truck-drone awareness information based on the new solution.

\begin{table}[htbp]
    \centering
    \caption{State Category}
    \vspace{-0.75em}
    \label{tab:state_variables}
    \begin{tabular}{p{0.25\linewidth}p{0.45\linewidth}p{0.10\linewidth}}
        \hline
        \textbf{Category} & \textbf{Variable definition and type} & \textbf{Symbol} \\
        \hline
        
        I. Variables corresponding to the search progress &
        \begin{tabular}[t]{@{}p{\linewidth}@{}}
            1. Float variable denoting the ratio of time budget consumed without improving the best solution \\
            2. Float variable denoting the ratio of time budget consumed
        \end{tabular} &
        \begin{tabular}[t]{@{}p{\linewidth}@{}}
            SR \\ \\ \\
            CR
        \end{tabular}
        \\
        \hline
        
        II. Variables corresponding to the solution quality&
        \begin{tabular}[t]{@{}p{\linewidth}@{}}
            3. Bool variable denoting whether the new solution is accepted \\
            4. Bool variable denoting whether the best solution is improved \\
            5. Bool variable denoting whether the new solution is better than the current solution \\
            6. Float variable denoting the difference between the objective values of the new and the best solutions
        \end{tabular} &
        \begin{tabular}[t]{@{}p{\linewidth}@{}}
            NA \\ \\
            BI \\ \\
            NC \\ \\ \\
            NB
        \end{tabular}
        \\
        \hline
        
        III. Variables corresponding to the truck-drone awareness information &
        \begin{tabular}[t]{@{}p{\linewidth}@{}}
            7. Float variable denoting the ratio of drone to truck customers \\
            8. Float variable denoting the ratio of drone to truck cost \\
            9. Float variable denoting the ratio of \textit{sortie} numbers to route numbers
        \end{tabular} &
        \begin{tabular}[t]{@{}p{\linewidth}@{}}
            RCU \\ \\
            RCO \\ \\
            RN
        \end{tabular}
        \\
        \hline
    \end{tabular}
\end{table}

\subsection{Action Space}

The action space $\mathcal{A}$ comprises four space vectors corresponding to the hyper-parameter settings of the \textit{destroy operator}, \textit{repair operator}, and \textit{removal rate}, as well as the time-dependent variable \textit{temperature}. The vectors for \textit{destroy operator} and \textit{repair operator} contain 4 and 6 indices, respectively, in the ALNS context (in \ref{subsection:alns}), and the vector for \textit{removal rate} includes values of 0.1, 0.2, and 0.3. Specifically, the \textit{temperature} vector includes 4 digits 1-4 unless otherwise stated, where each digit corresponds to a temperature candidate computed as $\alpha_i = 0.1 \cdot 1000^{\frac{i-1}{3}}, \quad i=1,\dots,4$.

\subsection{Reward Function}

\begin{figure}[htbp]
    \centering
    \includegraphics[width=0.47\textwidth, trim=0 10 0 10, clip]{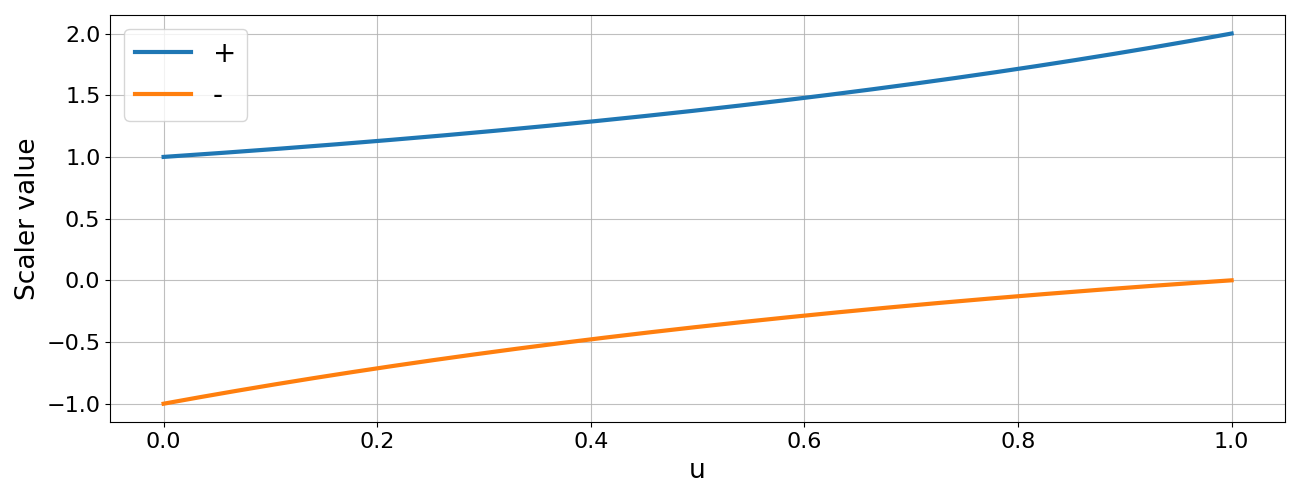}
    \vspace{-0.75em}
    \caption{The curve of the scaler value in the reward function.}
    \label{fig:reward_function}
\end{figure}

The reward function is defined as Equation \ref{equ:reward}:

\begin{equation}
    \mathrm{reward}(u,\eta)=
        \begin{cases}
        10\,\eta\left(1+\dfrac{e^{u}-1}{e-1}\right), & \eta \ge 0,\\[8pt]
        -10\,\eta\left(e^{-1}-\dfrac{e^{-u}}{1-e^{-1}}\right), & \eta < 0.
        \end{cases}
    \label{equ:reward}
\end{equation}
where $\eta \;=\; \frac{\mathrm{Cost}(s_{curr}) - \mathrm{Cost}(s_{new})}{\mathrm{Cost}(s_{curr})}$ denotes the reduction of the new cost relative to the current cost, while $u \in [0,1]$ signifies the utilization ratio of the time budget (refer to Algorithm \ref{alg:alns}).
The curve of the scaler (defined as $\mathrm{reward}(u,\eta)/\eta$) in the reward function is illustrated in Fig. \ref{fig:reward_function}.
We use an exponential time-dependent shaping term to reflect diminishing returns under a fixed time budget ratio: as the search progresses, further cost reductions become harder, so late-stage improvements are weighted more, while non-improving moves are penalized less near the end. This stage-aware reward facilitates model convergence and promotes early exploration alongside late exploitation.

\subsection{Transitions}

The state transition $P$ is learned by the interaction between the agent and the ALNS searching processes. Therefore, the agent can optimize a policy in a model-free manner to maximize the expected cumulative reward, thus directing ALNS towards high-quality solutions.

\section{Experiments and case study}

\subsection{Evaluation of the methods}
\label{subsection:Evaluation of the methods}

To evaluate our methods, we trained our model using two distinct combinations of states (in TABLE \ref{tab:state_variables}): one that exclusively incorporates Category I and II (model denoted as ALNS+DBD-DQN), and the other that includes truck-drone awareness information from Category III (model denoted as ALNS+DBD-DQN+TDA).
In this paper, we employ the synthetic dataset for instance generation. For consistency, we position the depot at the map's center, select a positive dimensional parameter $d$ and define the service area as $[-d,d]\times[-d,d]$. Then, we generate $n$ customers with coordinates $(x_i,y_i)\stackrel{\text{iid}}{\sim}U(-d,d)\times U(-d,d)$, and all of the distances between customers are calculated by Euclidean distance. For each customer $c_i$, we sample a probability $p_i\sim U(0,1)$, and if $p_i<0.86$ \cite{sacramento2019adaptive}, we assign the drone-eligible demand $q_{c_i} \sim U(0,2.27)\,\mathrm{kg}$; otherwise, we assign $q_{c_i} \sim U(2.27,68)\,\mathrm{kg}$ \cite{allain2013physics}. Additionally, we establish a substantial truck capacity of $Q^T=1300\,\mathrm{kg}$ and set the truck and drone speed as 35 and 50 mph.
The training and testing datasets are created by a 2-parameter instance descriptor $[n, d]$, and ten configurations are considered: [30, 20], [30, 30], [50, 30], [50, 50], [100, 50], [100, 70], [200, 70], [200, 80], [300, 80], and [300, 95]. For each configuration, 128 training instances and 10 test instances are generated, totaling 1280 and 100 instances, respectively.
The process of generating initial solutions (IS) for each instance is divided into three phases: the first phase employs the sequential Nearest Neighbor algorithm; the second phase utilizes global relocation moves both in-route and out-route or 2-opt move \cite{sacramento2019adaptive}; the third phase applies best global moves that convert truck customers into drone customers.

\begin{figure}[htbp]
    \centering
    \includegraphics[width=0.48\textwidth, trim=0 5 0 10, clip]{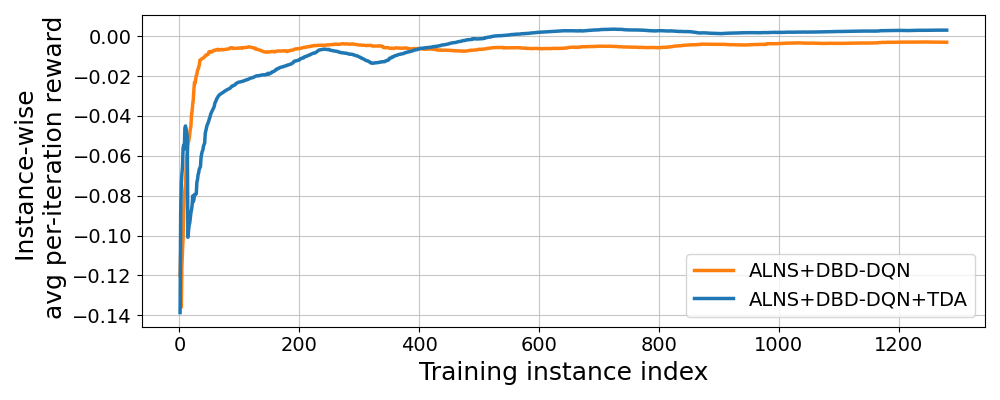}
    \vspace{-1.7em}
    \caption {Reward curve in the training episode.}
    \label{fig:reward_curve}
\end{figure}

For each instance, the suitable time budget is selected for both the training and testing phases, as well as the move times in second phase of initial solution generation based on the customer number (in TABLE \ref{tab:param_setting}). Furthermore, during training, if the optimal cost of an instance remains unchanged for 15\% of the time budget, we terminate the search for that instance.
In the training phase, we partition instances with the same customer number into small segments and cycle these segments across different instance sizes. This design smooths the change in training data distribution between consecutive updates, reducing the loss variance. Additionally, the trained models pass through each segment once to mitigate overfitting, and the instance-wise average reward curves are shown in Fig. \ref{fig:reward_curve}.
In the testing phase, we employ our trained model to evaluate all testing instances, conducting each test ten times.
All implementation was conducted on a server equipped with an Intel(R) Xeon(R) Gold 5220R CPU @ 2.20GHz, 256GB RAM, NVIDIA RTX A5000 * 2, and Ubuntu 20.04.6 LTS, and the code was written in Python 3.10.19.

\begin{table}[htbp]
    \centering
    \caption{Parameter settings for different instance size}
    \vspace{-0.75em}
    \label{tab:param_setting}
    \begin{tabular}{l|ccc}
        \toprule
        \textbf{Size} & \makecell{\textbf{Training} \\ \textbf{time budget}} & \makecell{\textbf{Testing} \\ \textbf{time budget}} & \makecell{\textbf{Move times of} \\ \textbf{IS 2nd phase}} \\
        \midrule
        30  & 30s & 10s & 5 \\
        50  & 60s & 20s & 10 \\
        100 & 120s & 50s & 20 \\
        200 & 240s & 200s & 40 \\
        300 & 480s & 450s & 80 \\
        \bottomrule
    \end{tabular}
\end{table}

\begin{figure*}[htbp]
    \centering
    \includegraphics[width=0.90\textwidth, trim=0 3 0 7, clip]{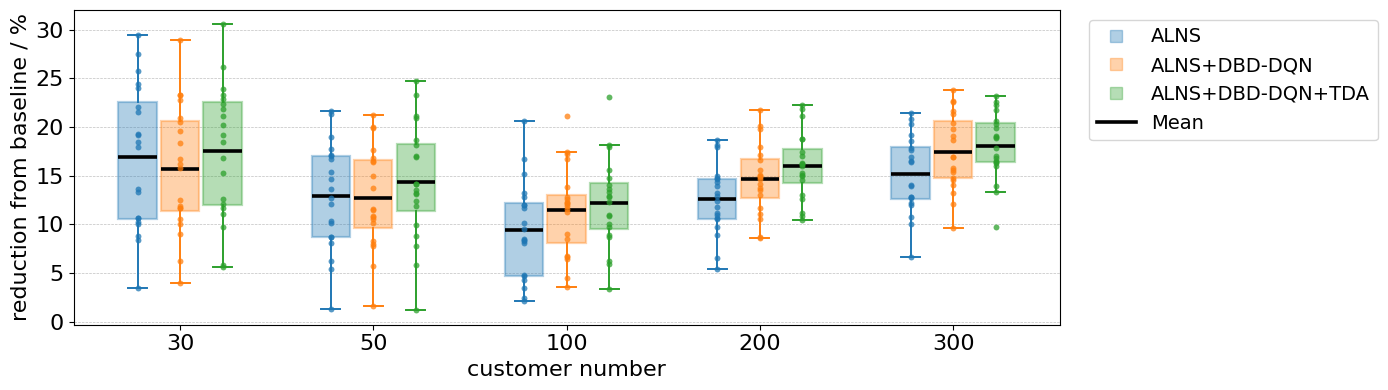}
    \vspace{-0.70em}
    \caption{Boxplot depicting relative percentile reduction of the best solution of models w.r.t. IS 3rd phase for different instance sizes. Each box denotes the inter-quartile range and the black line represents the mean value.}
    \label{fig:model_box_performance}
\end{figure*}

The testing result presents the performance comparison (as shown in TABLE \ref{tab:method_size_comparison}) of different models based on the reduction w.r.t baseline of IS 1st Phase, specifically the sequential nearest neighbor solution, which serves as the basic truck-only solution.
A scale effect is evident for ALNS+DBD-DQN, while it lacks effectiveness in smaller instances, where its average reduction is similar to or inferior to that of vanilla ALNS, its superiority becomes apparent as the problem size rises, suggesting that the acquired policy is increasingly advantageous in more extensive search domains. Conversely, ALNS+DBD-DQN+TDA consistently exhibits superior performance across all instance sizes, indicating that the supplementary truck-drone coordination information improves effectiveness in high-scalability settings. This corresponds to an average saving of $0.145–0.480 \mathrm{USD}$ per customer for each 1\% decrease, computed using the cost values reported in \cite{leslie2025analysis, kharpal2016firm}.
Fig. \ref{fig:model_box_performance} illustrates the distribution of percentage reduction w.r.t baseline of IS 3rd Phase (basic truck-drone cooperative solution) across different instance sizes. It is clear that ALNS+DBD-DQN+TDA demonstrates the most significant cost reduction and a more concentrated distribution across the majority of instance scales.

\begin{table*}[htbp]
    \centering
    \caption{Testing performance comparison across different instance sizes based on the reduction of the best solution of models w.r.t baseline of IS 1st Phase (Sequential NN). This table summarizes the $\mathrm{mean} \pm \mathrm{std}$ percentage reduction relative to the IS 1st Phase and lists the improvements achieved by IS in its subsequent phases.}
    \vspace{-0.75em}
    \label{tab:method_size_comparison}
    \begin{tabular}{l|ccc|c|c|c}
        \toprule
        \textbf{Size} & \textbf{IS 1st Phase} & \textbf{IS 2nd Phase} & \textbf{IS 3rd Phase} & \textbf{ALNS} & \textbf{ALNS+DBD-DQN} & \textbf{ALNS+DBD-DQN+TDA} \\
        \midrule
        30  & -- & 11.6706 & 16.3635 & 30.8255 $\pm$ 0.1991 & 29.7375 $\pm$ 0.1939 & \textbf{31.2928 $\pm$ 0.1939} \\
        50  & -- & 15.7457 & 20.1336 & 30.4502 $\pm$ 0.3196 & 30.3032 $\pm$ 0.3037 & \textbf{31.5799 $\pm$ 0.3895} \\
        100 & -- & 13.7862 & 18.3897 & 26.1406 $\pm$ 0.2477 & 27.7643 $\pm$ 0.2233 & \textbf{28.3619 $\pm$ 0.2179} \\
        200 & -- & 13.1552 & 16.5781 & 27.0801 $\pm$ 0.1362 & 28.8444 $\pm$ 0.1176 & \textbf{29.9398 $\pm$ 0.1159} \\
        300 & -- & 14.2587 & 17.0301 & 29.6631 $\pm$ 0.0928 & 31.5381 $\pm$ 0.0938 & \textbf{32.0486 $\pm$ 0.0705} \\
        \bottomrule
    \end{tabular}
\end{table*}

\subsection{Case study on a real-world road network of London}

A case study is developed utilizing a real-world road network derived from \textit{OpenStreetMap} data for London, UK, with synthetically generated depot and customers.
The network is centered at latitude and longitude $(51.5072, -0.1275)$ with a 30-mile radius and consists of 31,618 road segments, and we position the depot at the nearest point on the road network to this central location. 
We subsequently generate 50 customers to achieve a moderate customer density by sampling customer locations along the road network.
Specifically for each customer generation, we initially select a road segment with probability proportional to its length, and then place the customer at a position selected uniformly at random along the chosen segment. 
Meanwhile, a minimum Euclidean distance of 0.1 mile is required between customers to prevent excessive clustering, and the generation method preserves randomness while promoting an even spatial distribution over the road network.
Truck travel distances are calculated as shortest-path distances on the undirected road network, while drone travel distances are estimated using Euclidean distance.

\begin{figure*}[htbp]
  \captionsetup[subfloat]{font=footnotesize}
  \centering
      \subfloat[IS 1st Phase \\ $1471.68 \mathrm{USD}$ \\ 5 routes + 0 \textit{sortie}s]{\includegraphics[width=0.20\linewidth, trim=0 5 0 5, clip]{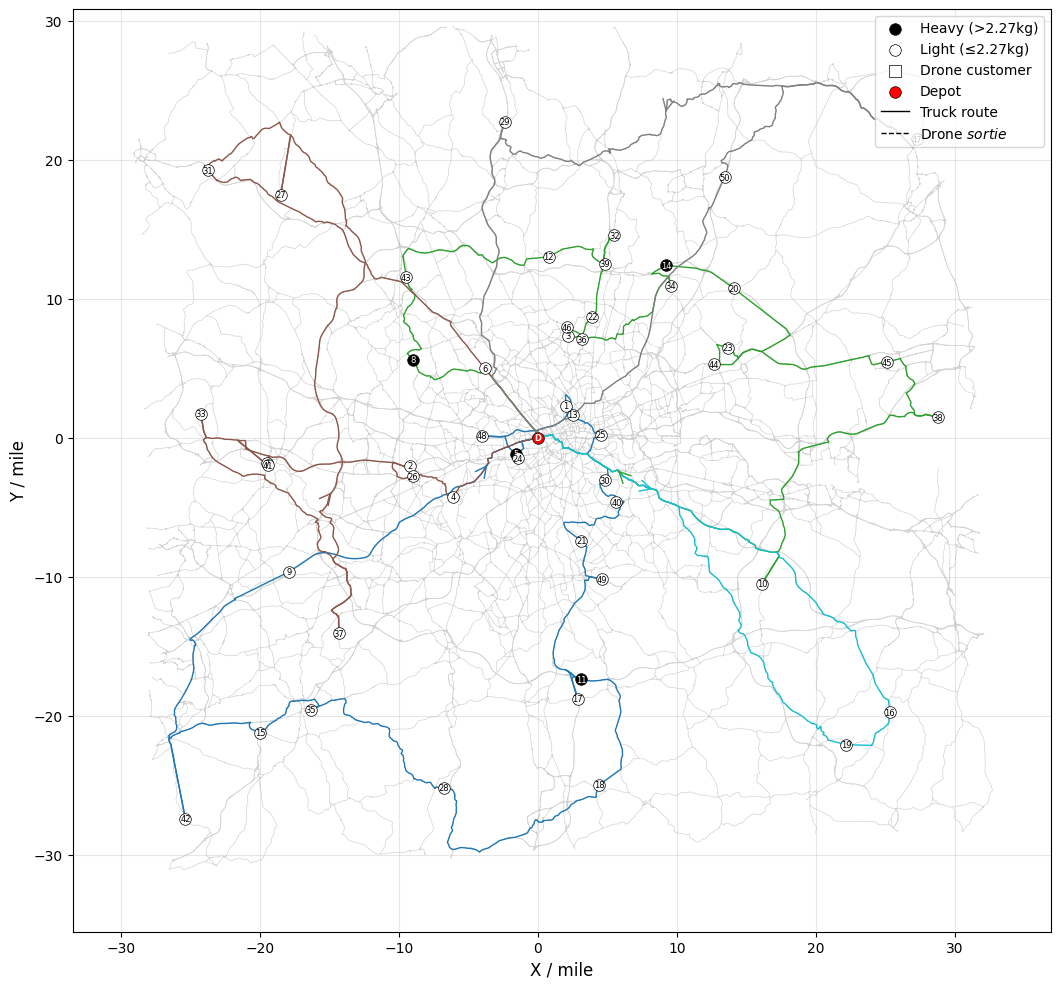}\label{fig:suba}}
      \hfill
      \subfloat[IS 3rd Phase \\ $1226.69 \mathrm{USD}$ \\ 5 routes + 11 \textit{sortie}s]{\includegraphics[width=0.20\linewidth, trim=0 5 0 5, clip]{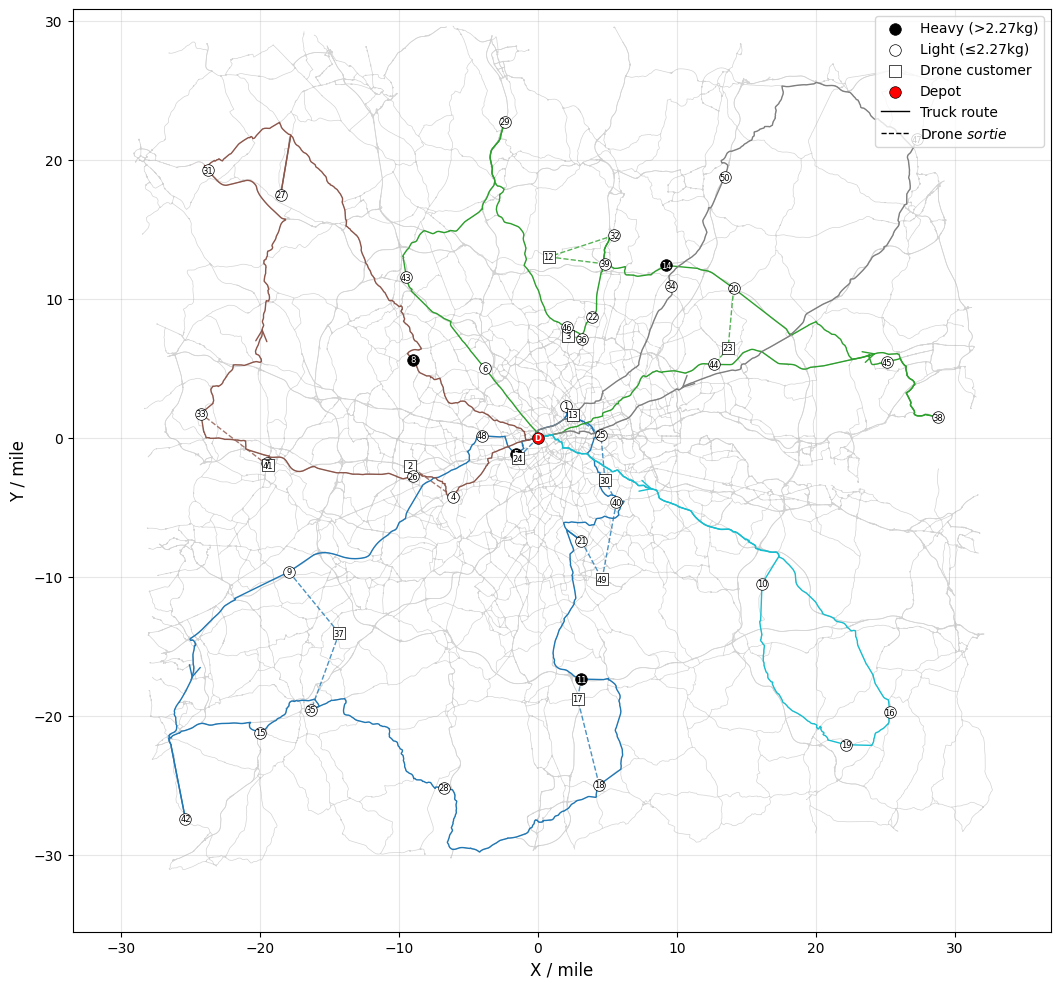}\label{fig:subb}}
      \hfill
      \subfloat[ALNS \\ $1052.33 \mathrm{USD}$ \\ 4 routes + 13 \textit{sortie}s]{\includegraphics[width=0.20\linewidth, trim=0 5 0 5, clip]{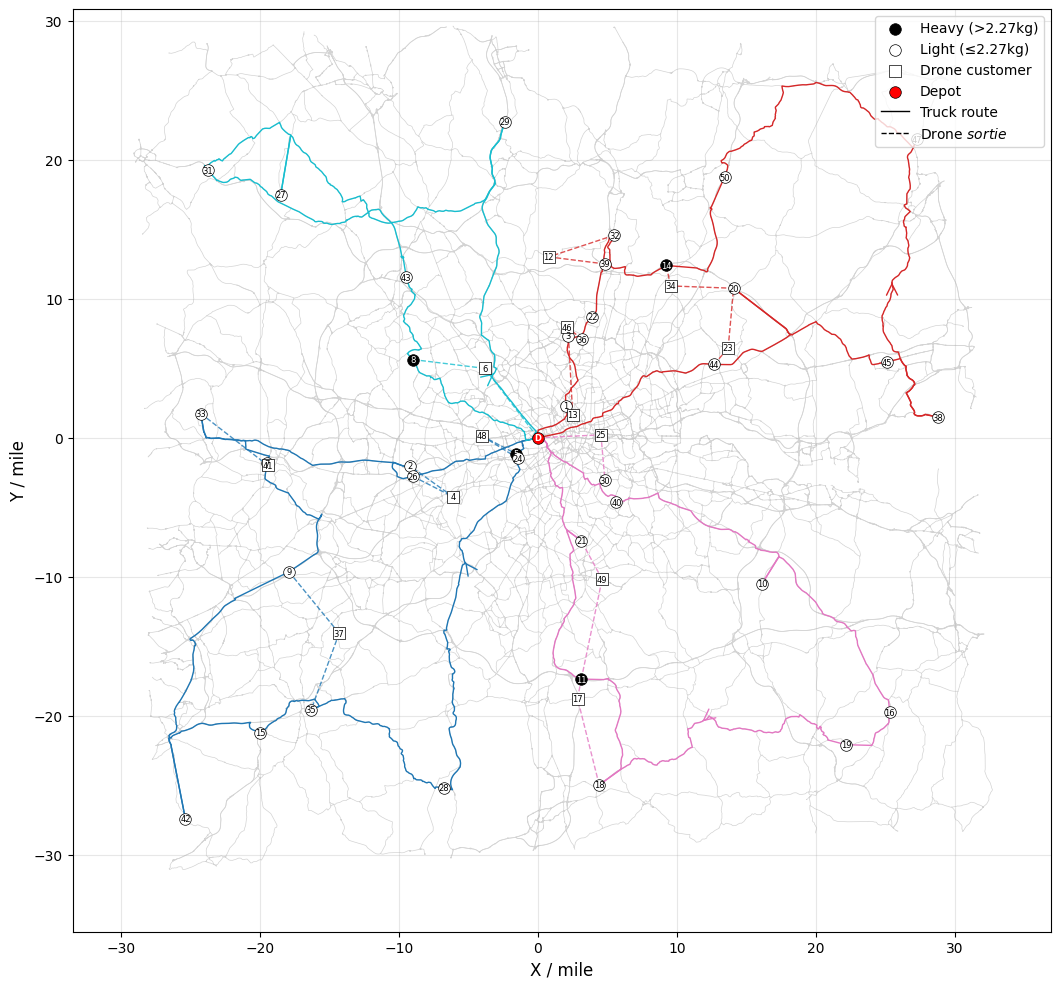}\label{fig:subc}}
      \hfill
      \subfloat[ALNS+DBD-DQN \\ $1050.16 \mathrm{USD}$ \\ 4 routes + 15 \textit{sortie}s]{\includegraphics[width=0.20\linewidth, trim=0 5 0 5, clip]{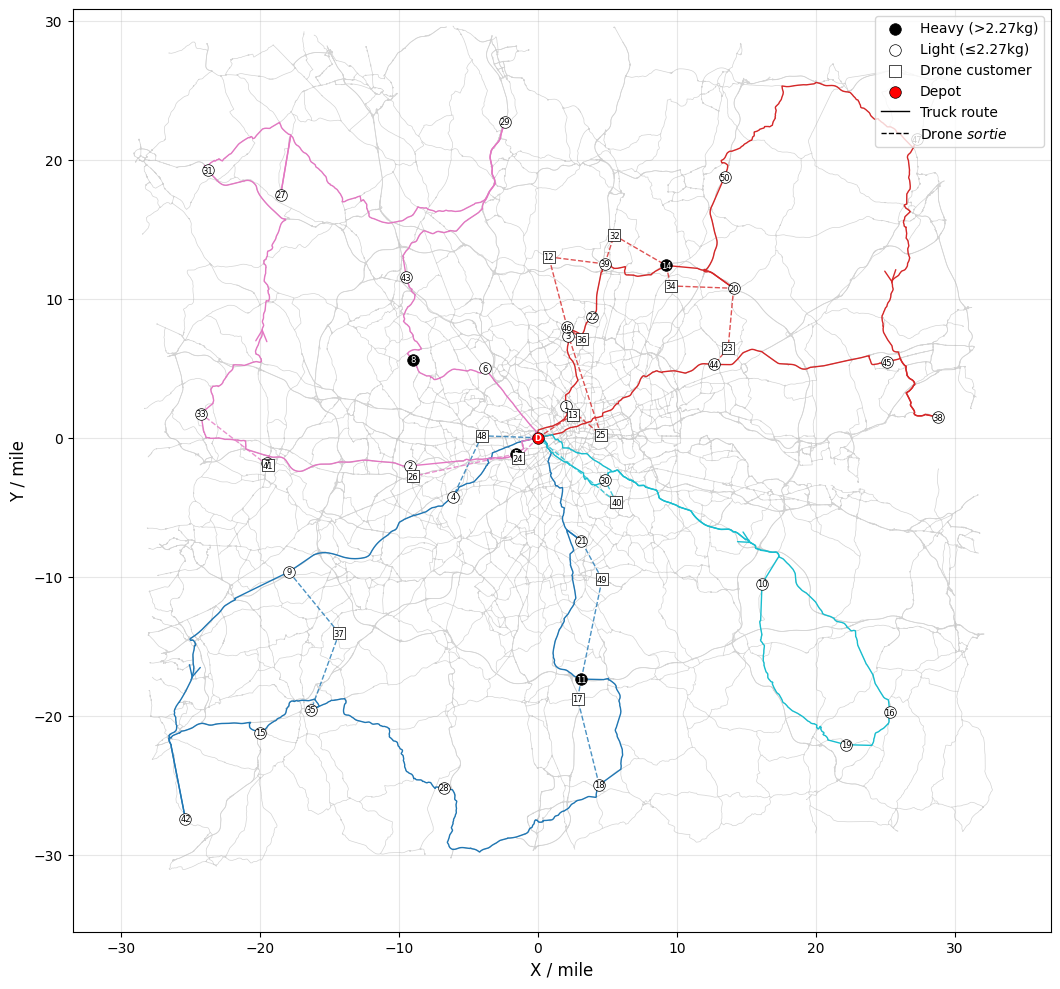}\label{fig:subd}}
      \hfill
      \subfloat[ALNS+DBD-DQN+TDA \\ $1037.58 \mathrm{USD}$ \\ 4 routes + 14 \textit{sortie}s]{\includegraphics[width=0.20\linewidth, trim=0 5 0 5, clip]{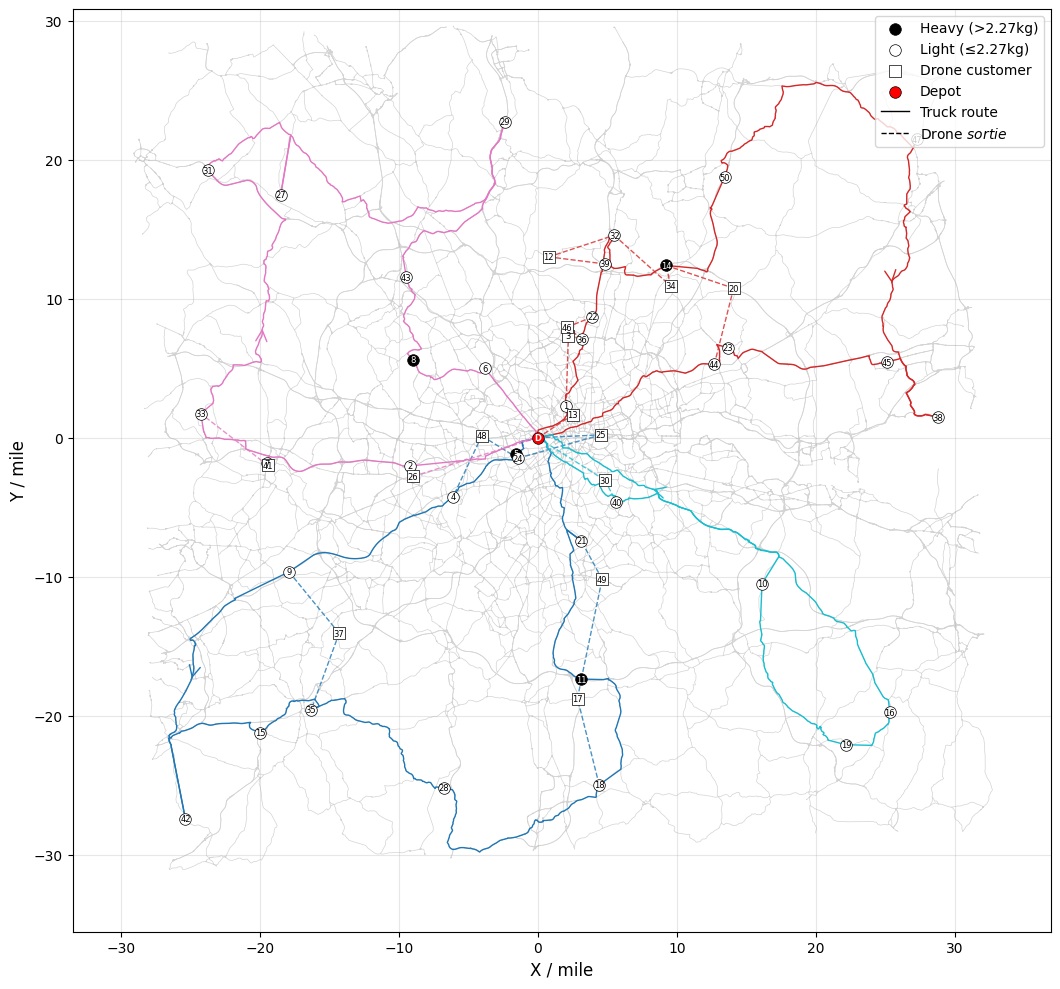}\label{fig:sube}}
  \vspace{-0.75em}
  \caption{The visualization of the solutions of the case study. For each sub-figure, the three-line caption includes the stage of the solution (top), the total cost in USD (middle), and the routing solution compositions (bottom).}
  \label{fig:case_visualization}
\end{figure*}


As shown in Fig. \ref{fig:case_visualization}, we display the visualization of the solution of IS 1st Phase (basic truck-only solution), IS 3rd Phase (basic truck-drone cooperative solution), ALNS (best solution), ALNS+DBD-DQN (best solution), and ALNS+DBD-DQN+TDA (best solution). 
With the truck speed set at 20 mph and drone speed set at 25 mph, it is shown that more \textit{sortie}s deployed could effectively save the total cost. Then, we perform a sensitivity study based on the drone characteristics of speed and endurance, with each setting repeated ten times, utilizing the ALNS+DBD-DQN+TDA model.

\begin{figure}[htbp]
    \centering
    
    \subfloat[Drone speed]{
        \includegraphics[width=0.48\textwidth, trim=0 15 0 20, clip]{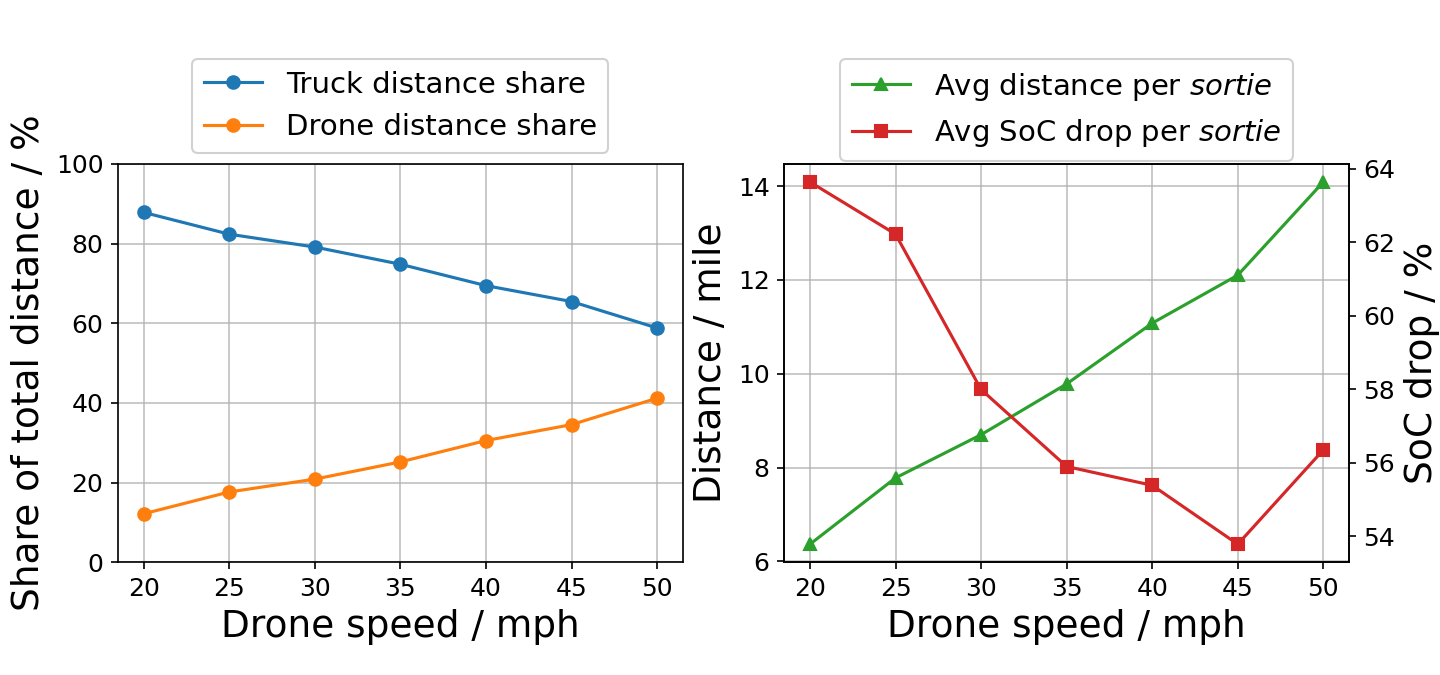}
        \label{fig:drone_speed}
    }

    \vspace{-1.10em}

    \subfloat[Drone endurance]{
        \includegraphics[width=0.48\textwidth, trim=0 15 0 20, clip]{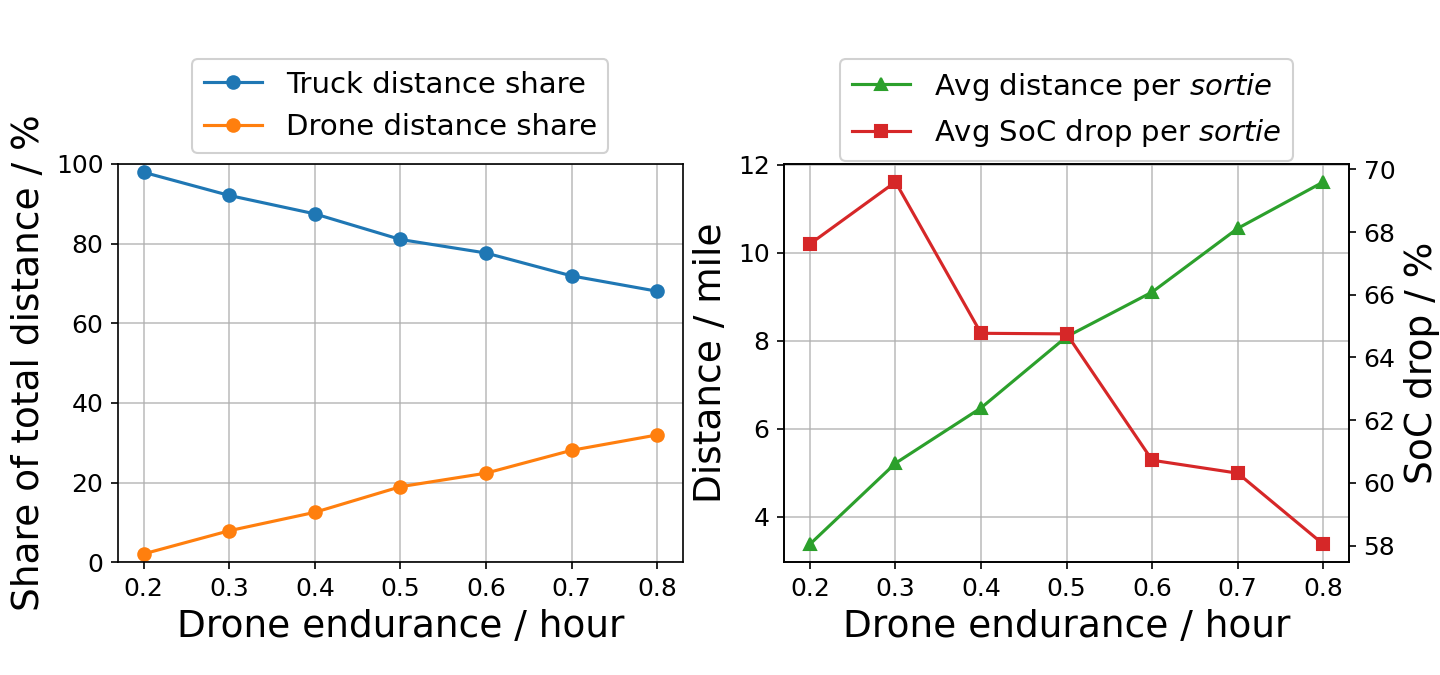}
        \label{fig:drone_endurance}
    }

    \vspace{-0.7em}
    \caption{Effects of drone characteristics on system performance: (left) truck and drone travel distance shares; (right) average distance and SoC drop per \textit{sortie}.}
    \label{fig:drone_sensitivity}
\end{figure}

Fig. \ref{fig:drone_speed} demonstrates the impact of drone speed on the distribution of workload between the truck and drone, as well as on per-\textit{sortie} performance. Assuming the drone endurance remains constant, when speed rises from 20 to 50 mph, the truck's distance share decreases from $87.8121\%$ to $58.8043\%$, signifying that drones with higher speed cover a greater proportion of the whole delivery trip. Concurrently, assuming the SoC drop is proportional to the endurance consumed, the average distance per \textit{sortie} increases from 6.3647 miles to 14.0872 miles, while the average state of charge (SoC) drop per \textit{sortie} typically decreases from $63.6467\%$ to $53.7799\%$, exhibiting a minor rebound at speed of 50 mph while still indicating an overall alleviation of endurance pressure and lower battery utilization per \textit{sortie} at elevated speeds.
Similarly, in Fig. \ref{fig:drone_endurance}, increasing drone endurance, with assumed constant speed, reallocates a larger share of travel distance from trucks to drones, and exhibits performance trends analogous to those observed under increasing drone speed.



\section{Conclusion}

We propose a hyper-metaheuristic for VRP-D that enhances ALNS with DRL to perform better search efficiency within strict time budgets.
The framework outlines the selection procedure for portfolio-extended ALNS hyper-parameters, conceptualized as a reinforcement learning process, characterized by innovative state space category extension and the design of RL agent network and reward function.
The evaluation results indicate the proposed algorithms surpass the baseline algorithms, particularly when combing the truck-drone awareness information, and the case study illustrates the algorithmic improvements and the impact of drone features on the solutions.
This innovative framework signifies a substantial advance in lightweight, high-efficiency decision-making for truck-drone cooperative delivery under limited runtime constraints.

Future research will initially broaden the ALNS operator portfolio and investigate the impact of portfolio length and composition on solution quality and search dynamics. Subsequently, we will perform a thorough sensitivity analysis for both truck and drone characteristics under more realistic operational models, such as physics-informed energy consumption models. Finally, we will conduct simulation-based assessments in more realistic contexts featuring larger customer populations and denser service areas.


\bibliographystyle{IEEEtran}
\bibliography{root} 
	
\end{document}